\documentclass[10pt,logo,copyright]{nv}
\usepackage[square,sort,comma,numbers]{natbib}
\usepackage[section]{placeins}
\usepackage{float}
\usepackage{longtable}
\usepackage{multirow}

\newcommand{\methodname}{Robota-PD}
\newif\ifsupplement
\supplementtrue
\newif\ifhasreferences
\hasreferencestrue

\makeatletter
\newcommand{\runningtitle}[1]{\gdef\@runningtitle{#1}}
\renewcommand{\abscontent}{%
  \noindent\parbox{\linewidth}{\absfont
    \textbf{Abstract:}\nobreakspace\theabstract}%
  \@ifundefined{@keywords}{}{%
    \vskip1em\noindent\keywordsfont Keywords: \@keywords}%
}
\makeatother

\titleformat{\paragraph}[runin]{\normalfont\normalsize\bfseries}{}{0pt}{#1}
\titlespacing*{\paragraph}{0pt}{5pt plus 1.5pt minus 1pt}{0.8em}

\renewcommand{\titlefont}{\color{nvidiagreen}\normalfont\bfseries\fontsize{16}{19}\selectfont}
\newcommand{\reporttable}{\small
  \renewcommand{\arraystretch}{1.16}
  \setlength{\tabcolsep}{5pt}
  \arrayrulecolor{black!35}}
\newcommand{\tablehead}[1]{\textbf{#1}\strut}
\newcommand{\tablegroup}[1]{{\color{nvidiagreen!65!black}\bfseries #1}}

\graphicspath{{figures/}{assets/}}
\hypersetup{colorlinks=true,linkcolor=nvidiagreen,citecolor=nvidiagreen,
  urlcolor=nvidiagreen,
  pdfsubject={Technical report}}

\title{Robota-PD: Compressing Reasoning and Accelerating Training in Robot-Use Agents via Privileged Distillation}
\runningtitle{Robota-PD: Compressing Reasoning and Accelerating Training in Robot-Use Agents via Privileged Distillation}
\hypersetup{pdftitle={Robota-PD: Compressing Reasoning and Accelerating Training in Robot-Use Agents via Privileged Distillation}}
\renewcommand{\today}{December 29, 2026}
\newcommand{\reportprojecturl}{https://robota-ai.github.io/robota-pd/}

\newcommand{\reportauthormark}[1]{\raisebox{0.55ex}{\normalfont\scriptsize #1}}
\newcommand{\reportauthorline}[1]{{\normalfont\bfseries\upshape
  \fontsize{10pt}{14pt}\selectfont #1}}
\author{%
  \makebox[\linewidth][l]{%
  \begin{minipage}{\textwidth}
  \raggedright
  \reportauthorline{\mbox{Peiran Wu\reportauthormark{*}},
    \mbox{Yunze Liu\reportauthormark{*}},
    \mbox{Jing Wang}, \mbox{Haonan Ge}, \mbox{Yuchao Gu}, \mbox{Jin Cao},
    \mbox{Yunong Liu}, \mbox{Zhuoyang Zhang}, \mbox{Wenkun He}, \mbox{Yecheng Wu},
    \mbox{Dantong Niu},
    \mbox{Zhen Dong}, \mbox{Yuke Zhu},
    \mbox{Linxi \textquotedblleft{}Jim\textquotedblright{} Fan}, \mbox{Song Han},
    \mbox{Han Cai\reportauthormark{\ensuremath{\dagger}}}}
  \par\vspace{5pt}
  {\normalfont\fontsize{10pt}{12pt}\selectfont
    NVIDIA\par}
  \vspace{4pt}
  {\normalfont\color{black!75}\fontsize{8pt}{10pt}\selectfont
    \reportauthormark{*}\,Equal contribution.\quad
    \reportauthormark{\ensuremath{\dagger}}\,Corresponding author.\par}
  \vspace{4pt}
  {\normalfont\fontsize{9pt}{11pt}\selectfont
    \href{\reportprojecturl}{\reportprojecturl}\par}
  \end{minipage}%
  }%
}
\hypersetup{pdfauthor={Peiran Wu, Yunze Liu, Jing Wang, Haonan Ge, Yuchao Gu, Jin Cao, Yunong Liu, Zhuoyang Zhang, Wenkun He, Yecheng Wu, Dantong Niu, Zhen Dong, Yuke Zhu, Linxi Fan, Song Han, Han Cai}}

\begin{abstract}
Robot-use agents place a vision-language model (VLM) inside the control loop, where long chains of thought slow each step and reinforcement learning (RL) is expensive.
We introduce \methodname{}, a privileged distillation method that reduces both costs within pure RL.
A student and a frozen teacher from the same VLM family start from the same state.
The teacher holds a privilege, either higher reasoning effort or simulator ground truth, and influences the student only through rewards and advantages.
\emph{Robota-PD-Fast} shortens the reasoning of an existing agent: low-effort success rises from 13.3\% to 46.3\% on LIBERO and from 17.7\% to 29.3\% on zero-shot RoboDojo, with $2.5$--$2.7\times$ fewer thinking tokens per turn.
\emph{Robota-PD-Lite} trains a new agent through an explicit perception harness.
From RGB alone, it reaches 72.7\% on LIBERO three-suite in 4k+ GPU-hours, compared with 73.6\% in 13k+ for the RL-trained agent PEAR.
On all four suites, it reaches 71.3\% in 6k+, compared with 74.4\% in 20k+.
It also lowers PEAR's 3D localization error on real images from 3.30 to 2.85\,cm and preserves the general capabilities of the base model.
\end{abstract}

\begin{document}
\maketitle
\vspace{0pt}
\begin{center}
  \includegraphics[width=\textwidth]{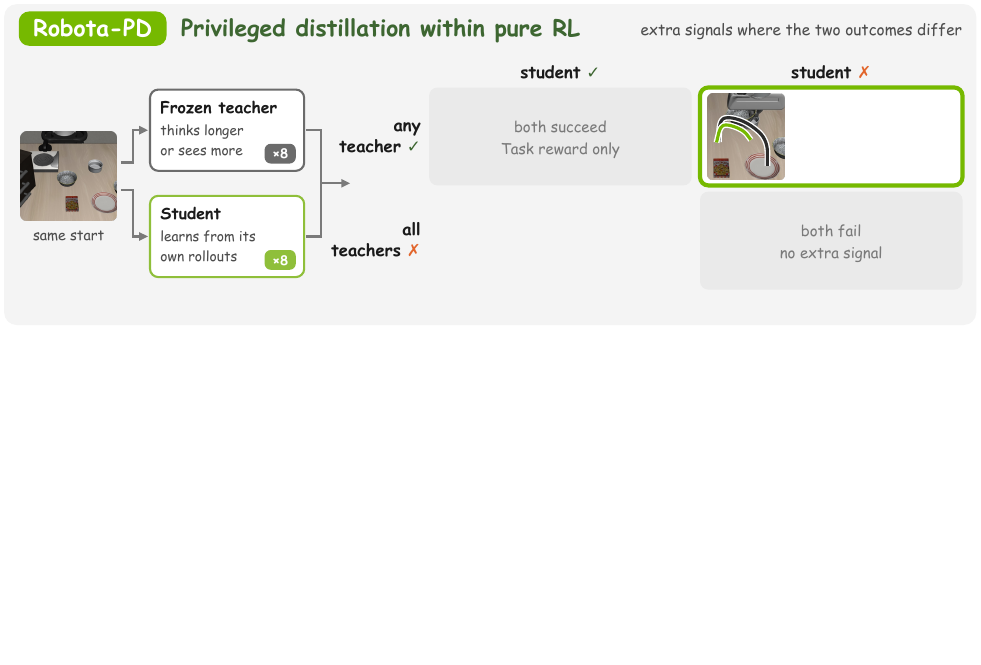}
  \captionof{figure}{\looseness=-1 \methodname{} and its two uses. The frozen teacher has either a higher reasoning effort or access to simulator ground truth. A student attempt gets an extra signal when its outcome differs from that of the teacher. $^\dagger$Official weights at step~148, trained on the same three suites.}
  \label{fig:teaser}
\end{center}
\clearpage

\begingroup
  \setcounter{tocdepth}{2}
  \setlength{\parskip}{0pt}
  \setlength{\baselineskip}{16pt}
  \hypersetup{linktoc=all}
  \pdfbookmark[1]{Contents}{contents}
  \tableofcontents
\endgroup
\clearpage

\section{Introduction}
\label{sec:introduction}

General-purpose manipulation requires turning images and language instructions into reliable physical actions~\citep{ora2026,zhang2026harness,lu2026aspire}.
Vision-language-action (VLA) policies learn this mapping by supervised fine-tuning on task demonstrations, and they often degrade when goals or instructions shift~\citep{intelligence2025pi_,intelligence2026pi_}.
Robot-use agents (RUAs) instead put a vision-language model (VLM) directly inside the control loop~\citep{liu2026robota,tang2026training,gpt-6-astra}.
Like a computer-use agent that works from screenshots~\citep{skydive}, an RUA reads images and the robot state, reasons in a chain of thought (CoT), and outputs end-effector poses or tool calls.
Proprietary frontier models are currently the best at this, and open-source VLMs remain well behind.

One way to close this gap is to distill from frontier models offline.
Successful rollouts are collected from systems such as GPT-6 Astra or Claude Opus and imitated by supervised fine-tuning~\citep{guo2026fast,si2026pyrua,fan2026captain}.
The student is then bounded by the external teacher, the rollouts are expensive to collect, and imitation gives little practice in recovering from errors.
The other way is online reinforcement learning (RL) in simulation.
PEAR~\citep{tang2026training} shows that an open-source model can learn control and self-correction in this way, without human demonstrations or external teachers, and we follow this route.

RL for robot-use agents still has two costs.
The first is \emph{inference}.
Agents trained with RL write long CoT traces at every turn, which adds latency, and their success rate drops sharply when the reasoning effort is reduced.
The second is \emph{training}.
Learning long, multi-turn tasks from a binary outcome takes more than ten thousand GPU-hours.
The outcome also says nothing about 3D perception, so a policy that outputs poses directly can fit the geometry of the simulator and lose accuracy on real images.
Neither cost should be reduced at the expense of the general capabilities of the base model.

We address both costs with \emph{privileged distillation}.
A teacher that reasons longer or sees more trains, online, a student that has to act without this privilege.
Our method, \methodname{}, uses a frozen teacher and a trainable student from the same open-source VLM family~\citep{wu2026marc,wu2026omarc} (Section~\ref{sec:dual-branch-dapo}).
Both start from the same state, and their outcomes are compared (Figure~\ref{fig:teaser}).
If the teacher succeeds and the student fails, a Trajectory reward tells the student how close it came to moving the objects as the teacher did.
If the student succeeds and the teacher fails, a beyond-teacher Boost strengthens the update, so that the teacher does not become a ceiling.
The training is pure RL.
The student learns only from its own rollouts, with no supervised fine-tuning or token matching.

\textbf{Robota-PD-Fast} (Section~\ref{sec:robota-fast-method}) reduces the cost of inference.
It starts from PEAR, whose reasoning effort can be set at inference and which was trained only at a high setting, xhigh.
The teacher keeps this setting as its privilege.
The student runs at low effort, and a CoT reward shortens its reasoning without trading away task success.
\textbf{Robota-PD-Lite} (Section~\ref{sec:explicit-harness}) reduces the cost of training.
It starts from the base model, and the privilege of the teacher is simulator ground truth.
The model perceives the scene through an explicit multi-view harness, in which it states its own 3D estimates, and a Perceptual reward scores these estimates against simulator ground truth during training.
Teacher and student are first trained separately, and the student then continues against the frozen teacher.
It is deployed from RGB alone.

After 40 training steps, Robota-PD-Fast raises low-effort success from 13.3\% to 46.3\% on the LIBERO four-suite benchmark~\citep{liu2023libero} and from 17.7\% to 29.3\% on RoboDojo~\citep{chen2026robodojo}, on which it was not trained.
It uses $2.5$--$2.7\times$ fewer thinking tokens per turn.
Robota-PD-Lite reaches 72.7\% on LIBERO three-suite with 4k+ equivalent H100 GPU-hours, on par with PEAR LIBERO-only, the version of PEAR trained only on LIBERO, after training on the same three suites (73.6\% with 13k+).
After further training with LIBERO-Long, it reaches 71.3\% on all four suites with 6k+ GPU-hours, compared with 74.4\% with 20k+ for PEAR LIBERO-only.
On real images from BOP YCB-Video~\citep{rojtberg2024ycb}, Robota-PD-Lite has a mean 3D localization error of 2.85\,cm, compared with 3.30\,cm for PEAR LIBERO-only.

\noindent Our contributions are:
\begin{itemize}[leftmargin=*,topsep=2pt,itemsep=2pt,parsep=0pt]
  \item \textbf{Method.} We propose privileged distillation within pure RL, with a Trajectory reward that guides the student and a beyond-teacher Boost that lets it improve beyond the teacher.
  \item \textbf{Shorter reasoning.} Robota-PD-Fast raises the low-effort success of an existing agent with less thinking, also on a dual-arm robot it was not trained on.
  \item \textbf{Cheaper training.} Robota-PD-Lite is on par with PEAR LIBERO-only trained on the same three suites, with over $2.7\times$ less compute, extends to four suites, and is similarly robust to perturbations.
  \item \textbf{Perception and general capabilities.} Robota-PD-Lite localizes objects in real images better than the base model and PEAR LIBERO-only, and it keeps the general capabilities of the base model.
\end{itemize}

\section{Method}
\label{sec:method}

\begin{figure}[!htbp]
  \centering
  \includegraphics[width=\linewidth]{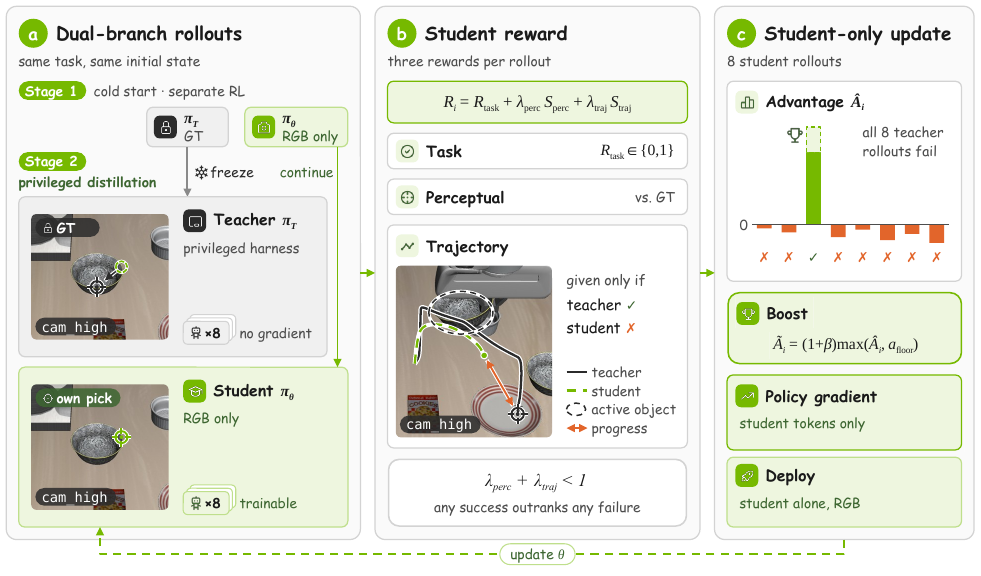}
  \caption{Training with \methodname{}, shown for Robota-PD-Lite. (a) Stage~1 trains teacher and student separately. In Stage~2, the teacher is frozen, and both roll out from the same initial state. (b) The student rollouts are scored, with the teacher rollouts as reference for the Trajectory reward. (c) The Boost changes the advantage of a success, not its reward. GT is simulator ground truth.}
  \label{fig:method_overview}
\end{figure}

\begin{figure}[!htbp]
  \centering
  \includegraphics[width=\linewidth]{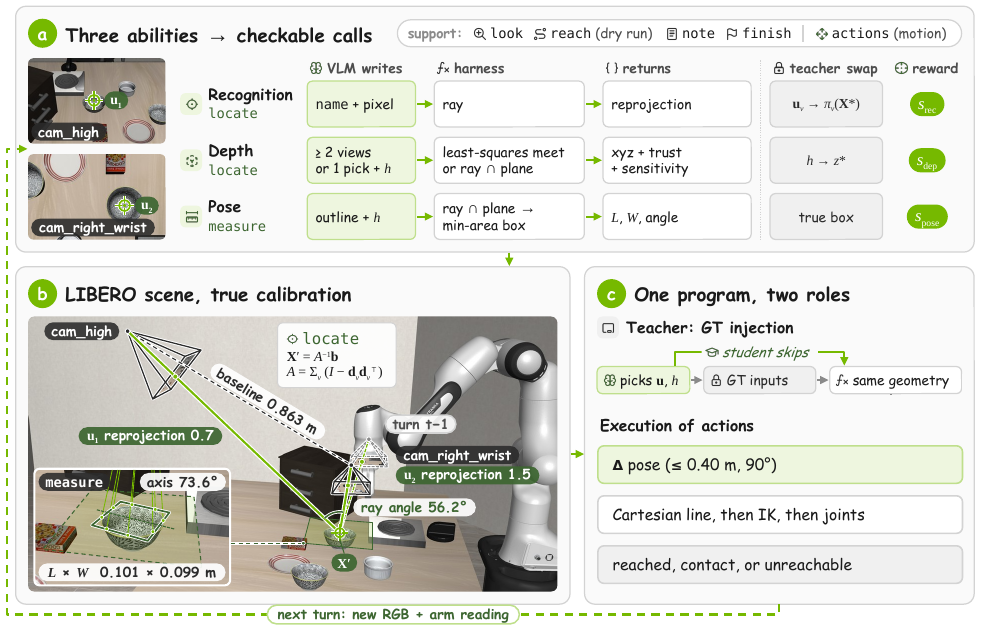}
  \caption{The perception harness of Robota-PD-Lite. (a) What the VLM writes and what the harness returns for each call. (b) \texttt{locate} intersects the rays of two views, and \texttt{measure} fits a box on a plane. (c) The harness is the same for teacher and student, but the inputs of the teacher are replaced by simulator ground truth.}
  \label{fig:explicit_harness}
\end{figure}

\methodname{} trains robot-use agents by RL in simulation.
Its core is frozen-teacher dual-branch privileged distillation, an online RL algorithm that pairs a trainable student with a frozen privileged teacher from the same model family (Section~\ref{sec:dual-branch-dapo}, Figure~\ref{fig:method_overview}).
We apply it in two settings.
Robota-PD-Fast shortens reasoning at low effort (Section~\ref{sec:robota-fast-method}, Figure~\ref{fig:robota-fast-method}), and Robota-PD-Lite speeds up training with an explicit multi-view perception harness (Section~\ref{sec:explicit-harness}, Figure~\ref{fig:explicit_harness}).

\subsection{Frozen-Teacher Dual-Branch Privileged Distillation}
\label{sec:dual-branch-dapo}

\paragraph{Preliminaries: GRPO and DAPO.}
Given a task instance $\xi$, we sample a group of $G$ rollouts $\{\tau_i\}_{i=1}^{G}$ from the current policy $\pi_\theta$ and compute their scalar returns $\{R_i\}_{i=1}^{G}$.
Following DAPO~\citep{yu2026dapo}, dynamic sampling removes groups with zero variance ($\operatorname{Var}(\{R_i\}) = 0$), so that every group in the batch $\mathcal{B}$ carries a gradient signal.
The policy is updated with a token-mean objective over the assistant tokens $\mathcal{M}_i$, using the group-normalized advantages of GRPO~\citep{shao2024deepseekmath}:
\begin{equation}
  \mathcal{L}(\theta)
  = -\frac{1}{\sum_{i \in \mathcal{B}} |\mathcal{M}_i|}
    \sum_{i \in \mathcal{B}} \sum_{t \in \mathcal{M}_i}
    \hat{A}_i \log \pi_\theta(y_{i,t} \mid c_{i,t}),
  \qquad
  \hat{A}_i = \frac{R_i - \mu_S}{\sigma_S + \varepsilon},
  \label{eq:dapo-obj}
\end{equation}
where $\mu_S$ and $\sigma_S$ are the mean and population standard deviation of the returns in the group and $\varepsilon$ is a small constant.
Each training step performs a single gradient update, without importance clipping or a KL penalty.
At a unit importance ratio, the clipped GRPO/DAPO surrogate has exactly the same gradient as Equation~\eqref{eq:dapo-obj}.
\ifsupplement Appendix~\ref{sec:appendix} describes the asynchronous implementation.\fi

\paragraph{Dual-branch rollouts.}
We pair the student $\pi_\theta$ with a frozen teacher $\pi_T$ from the same model family that holds a privilege, either higher reasoning effort or simulator ground-truth inputs.
The student never receives this privilege as an input, in training or at deployment.
Simulator ground truth enters its training only through the rewards.
For each task instance $\xi$, we roll out $G$ student trajectories $\{\tau_i\}_{i=1}^{G}$ and $G_T$ teacher trajectories $\{\tau_T^{(k)}\}_{k=1}^{G_T}$ from the same initial state.
The teacher rollouts are masked out of the loss and excluded from $\mu_S$ and $\sigma_S$.
They serve only as online references for scoring the student.
Unlike distillation methods that match teacher tokens or logits, the student never imitates the text of the teacher, and every gradient comes from its own rollouts.

The Task reward $R_{\text{task}}(\tau) = \mathbb{I}[\text{success}(\tau)] \in \{0, 1\}$ is binary.
We write $s_i = R_{\text{task}}(\tau_i)$ for the outcome of a student rollout and $R_T^{\max} = \max_{k} R_{\text{task}}(\tau_T^{(k)})$ for the best teacher outcome.
In two cases, the comparison with the teacher adds information to the Task reward.
If the teacher succeeds and the student fails ($R_T^{\max} = 1$, $s_i = 0$), the task is solvable from this state, and the \emph{Trajectory reward} guides the student toward a successful reference.
If the student succeeds and every teacher rollout fails ($R_T^{\max} = 0$, $s_i = 1$), the student has found behavior that the teacher lacks, and the \emph{beyond-teacher Boost} amplifies its update.

\paragraph{Trajectory reward.}
The Trajectory reward compares the effect of a rollout on the objects rather than the motion of the arm.
For a teacher reference $\tau_T$, the active objects $\mathcal{O}_{\text{act}}$ are those that the teacher displaces by more than a threshold $\delta_T$.
The reward aligns their 3D motion:
\begin{equation}
  S_{\text{traj}}(\tau_i, \tau_T)
  = \left[\frac{1}{|\mathcal{O}_{\text{act}}|} \sum_{o \in \mathcal{O}_{\text{act}}} \Big((1 - w_r)\,s_{\text{obj}}(o) + w_r\,s_{\text{reach}}(o)\Big)\right]
  \cdot \max\!\big(0,\, 1 - \eta_{\text{rej}}\, r_{\text{rej}}^S\big).
  \label{eq:straj}
\end{equation}
Here $s_{\text{obj}}(o) \in [0, 1]$ combines goal progress with the similarity of the 3D object paths under dynamic time warping, and it counts only if the student actually moves the object (by at least $\delta_S$).
The term $s_{\text{reach}}(o) \in [0, 1]$, with weight $w_r \in (0, 1)$, scores how close the gripper comes to the object and provides a signal early in training, before the student can move anything.
Both path similarity and reach decay exponentially with distance at length scale $\sigma$.
The last factor discounts a rollout by the share $r_{\text{rej}}^S \in [0, 1]$ of its calls that are rejected as invalid, with $\eta_{\text{rej}} > 0$, so that $S_{\text{traj}}(\tau_i, \tau_T) \in [0, 1]$.
When several teacher rollouts succeed, we use the best-aligned one, $S_{\text{traj}}(\tau_i, \{\tau_T^{(k)}\}_{k=1}^{G_T}) = \max_{k:\, R_{\text{task}}(\tau_T^{(k)})=1} S_{\text{traj}}(\tau_i, \tau_T^{(k)})$.
The reward enters the return with weight $\lambda_{\text{traj}} > 0$ and only when $R_T^{\max} = 1$ and $s_i = 0$, which concentrates dense shaping on recoverable failures.

\paragraph{Beyond-teacher Boost.}
A success that the teacher does not reach should lead to a strong update, but group normalization weakens it as the student improves.
Consider an idealized group with $m \in \{1, \dots, G-1\}$ successes of mean return $\bar{R}_+$ and $G - m$ failures of mean return $\bar{R}_- = \bar{R}_+ - \Delta$ ($\Delta > 0$).
Neglecting the spread within each class and $\varepsilon$, we have $\mu_S = \bar{R}_- + \frac{m}{G}\Delta$ and $\sigma_S = \frac{\Delta}{G}\sqrt{m(G-m)}$, so each success receives
\begin{equation}
  \hat{A}_i = \frac{\bar{R}_+ - \mu_S}{\sigma_S} = \sqrt{\frac{G - m}{m}}.
  \label{eq:adv-compression}
\end{equation}
This advantage does not depend on $\Delta$ and drops below $1$ once $m > G/2$.
At $m = G$ it is undefined ($\sigma_S = 0$), and such equal-return groups are filtered out.
We call this effect \emph{group-normalization compression}.
To counter it, we replace $\hat{A}_i$ in Equation~\eqref{eq:dapo-obj} with
\begin{equation}
  \tilde{A}_i =
  \begin{cases}
    (1 + \beta)\,\max\!\big(\hat{A}_i,\; a_{\text{floor}}\big),
    & \text{if } s_i = 1,\ R_T^{\max} = 0, \text{ and the teacher group is complete}, \\[4pt]
    \hat{A}_i,
    & \text{otherwise},
  \end{cases}
  \label{eq:beat-boost}
\end{equation}
where $\beta > 0$ is the boost factor and $a_{\text{floor}} > 0$ is a floor on the advantage.
A teacher group is complete when all $G_T$ teacher rollouts finish before the timeout.
Every beyond-teacher success in a retained group with a complete teacher group thus receives an advantage of at least $(1 + \beta)\,a_{\text{floor}} > 0$ and strictly outranks every failure in that group.
The rewards themselves are unchanged, and the student can keep improving past the frozen teacher.

\Needspace{6\baselineskip}
\subsection{Robota-PD-Fast: Shorter Reasoning at Low Effort}
\label{sec:robota-fast-method}

\begin{figure}[!htbp]
  \centering
  \includegraphics[width=\linewidth]{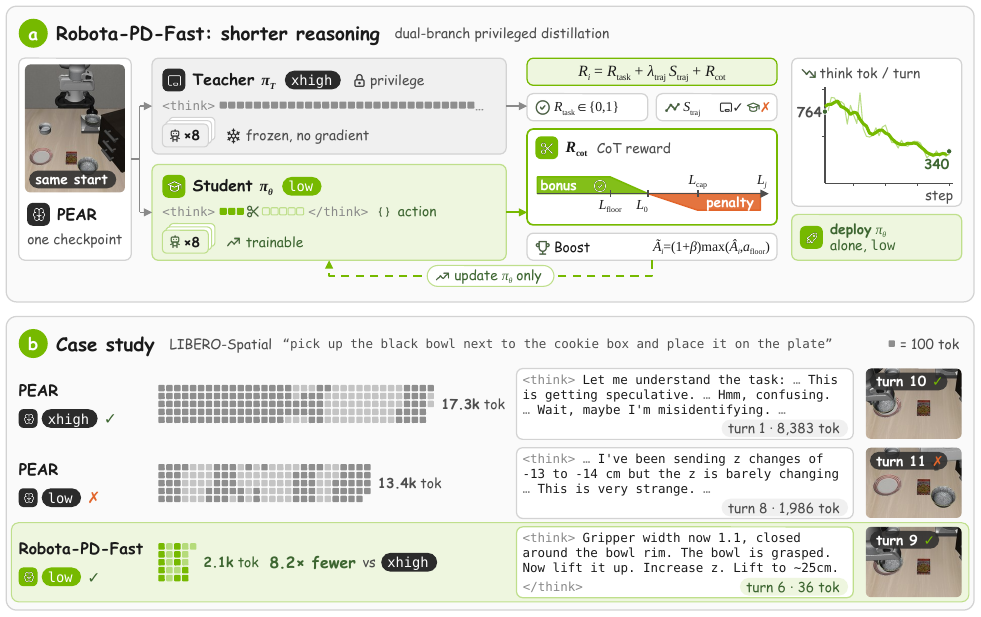}
  \caption{Robota-PD-Fast. (a) Training: the teacher runs at xhigh effort and the student at low effort. The inset shows mean thinking tokens per turn over the 40 training steps. (b) One LIBERO-Spatial episode. PEAR solves it at xhigh effort but not at low effort, and Robota-PD-Fast solves it at low effort.}
  \label{fig:robota-fast-method}
\end{figure}

\paragraph{Setup and return.}
Robota-PD-Fast applies dual-branch privileged distillation to black-box manipulation, where the policy outputs actions directly (Figure~\ref{fig:robota-fast-method}).
Teacher and student start from the same PEAR LIBERO-only checkpoint.
The frozen teacher $\pi_T$ has the privilege of xhigh effort over the student $\pi_\theta$, which is trained at low effort.
The return of a student rollout is
\begin{equation}
  R_i = R_{\text{task}}(\tau_i)
      + \lambda_{\text{traj}}\,\mathbb{I}\!\big[R_T^{\max} = 1,\ s_i = 0\big]\, S_{\text{traj}}\big(\tau_i, \{\tau_T^{(k)}\}_{k=1}^{G_T}\big)
      + R_{\text{cot}}(\tau_i),
  \label{eq:fast-total-reward}
\end{equation}
which adds a CoT reward $R_{\text{cot}}$ to the Task and Trajectory rewards.
Advantages follow the beyond-teacher Boost in Equation~\eqref{eq:beat-boost}.

\paragraph{CoT reward.}
The CoT reward should remove redundant deliberation while keeping the reasoning that a task needs.
It counts the thinking tokens $\{L_j\}_{j=1}^{T_i}$ generated before \texttt{</think>} in each of the $T_i \ge 1$ turns and combines a penalty for long turns with a bonus for concise successes, $R_{\text{cot}}(\tau_i) = R_{\text{pen}}(\tau_i) + R_{\text{bonus}}(\tau_i)$.
Both terms share the thresholds $0 \le L_{\text{floor}} < L_0 < L_{\text{cap}}$.

\emph{Dead-zone length penalty.}
Turns up to $L_0$ tokens are free, which preserves necessary reasoning.
Beyond $L_0$, the penalty grows with the normalized excess $e_j$ and saturates at $L_{\text{cap}}$:
\begin{equation}
  \begin{aligned}
  e_j &= \operatorname{clip}\!\left(\frac{L_j - L_0}{L_{\text{cap}} - L_0},\; 0,\; 1\right), \\[4pt]
  R_{\text{pen}}(\tau_i) &=
  \begin{cases}
    -\lambda_{\text{pen}}, & \text{if } \tau_i \text{ exhausts the response budget}, \\[4pt]
    -\lambda_{\text{pen}}\,\big(w_m\,\bar{e} + (1 - w_m)\,\max_{j} e_j\big), & \text{otherwise},
  \end{cases}
  \end{aligned}
  \label{eq:cot-penalty}
\end{equation}
where $\bar{e} = \frac{1}{T_i}\sum_{j=1}^{T_i} e_j$, $\lambda_{\text{pen}} > 0$, and $w_m \in [0, 1]$.
The mean term suppresses rollouts that are verbose throughout, and the maximum suppresses a single stalled turn.

\emph{Success-gated bonus.}
A linear bonus rewards short thinking, but only in valid successful rollouts, which excludes budget exhaustion and parse errors:
\begin{equation}
  R_{\text{bonus}}(\tau_i)
  = \lambda_{\text{bonus}}\,\mathbb{I}\!\big[\text{valid success}(\tau_i)\big]\,\operatorname{clip}\!\left(\frac{L_0 - \bar{L}}{L_0 - L_{\text{floor}}},\; 0,\; 1\right),
  \label{eq:cot-bonus}
\end{equation}
where $\bar{L} = \frac{1}{T_i}\sum_{j=1}^{T_i} L_j$ and $\lambda_{\text{bonus}} > 0$.

We set $\lambda_{\text{pen}} + \lambda_{\text{traj}} < 1$.
Every successful rollout then outranks every failed one, even under the maximum length penalty, so the student cannot trade task success for brevity.

\Needspace{6\baselineskip}
\subsection{Robota-PD-Lite: Training with a Perception Harness}
\label{sec:explicit-harness}

\paragraph{Explicit perception harness.}
Robota-PD-Lite replaces black-box pose prediction with a \emph{harness} protocol, in which the model states its own 3D estimates through tool calls.
Many harnesses wrap external detectors, segmentation backbones, or depth networks.
Ours contains no vision model and only performs deterministic geometry.

At each turn, the VLM observes two calibrated RGB views (\texttt{cam\_high} and \texttt{cam\_right\_wrist}), the proprioceptive state, the language instruction, and a condensed interaction history.
It returns a JSON response with tool calls from $\{\texttt{locate}, \texttt{measure}, \texttt{look}, \texttt{reach}, \texttt{note}, \texttt{finish}\}$ and Cartesian motion increments, which are executed by inverse kinematics (IK).
\texttt{locate} takes normalized 2D image coordinates $\mathbf{u}$ predicted by the VLM and unprojects them with the calibrated camera intrinsics and extrinsics.
It recovers a 3D position by least-squares triangulation of rays from multiple views, or by intersecting one ray with a plane at height $h$, and reports the reprojection check and sensitivity.
\texttt{measure} projects outline points onto the plane $z = h$ and fits a minimum-area oriented box, which gives the footprint and the grasp yaw.
\texttt{look} overlays reprojected points on the images, and \texttt{reach} checks IK feasibility.

\paragraph{Two-stage training.}
In Stage~1, the privileged teacher $\pi_T$ and the RGB-only student $\pi_\theta$ are trained separately from the base model.
The teacher optimizes the Task reward in a \emph{privileged harness}, which replaces the inputs of \texttt{locate} and \texttt{measure} with projected simulator ground-truth coordinates and heights and then runs the same geometry engine\ifsupplement\ (Appendix~\ref{sec:appendix})\fi.
The student learns from a cold start in the unprivileged harness, from RGB observations alone, with the Task and Perceptual rewards.
In Stage~2, we freeze the teacher and continue training the student with dual-branch privileged distillation (Section~\ref{sec:dual-branch-dapo}), still in the unprivileged harness.
At deployment, the student works from RGB alone.

\paragraph{Return.}
In Stage~2, each student rollout $\tau_i$ receives
\begin{equation}
  R_i = R_{\text{task}}(\tau_i)
      + \lambda_{\text{perc}}\, S_{\text{perc}}(\tau_i)
      + \lambda_{\text{traj}}\,\mathbb{I}\!\big[R_T^{\max} = 1,\ s_i = 0\big]\, S_{\text{traj}}\big(\tau_i, \{\tau_T^{(k)}\}_{k=1}^{G_T}\big),
  \label{eq:total-reward}
\end{equation}
which adds a Perceptual reward $S_{\text{perc}}$ to the Task and Trajectory rewards.
The Trajectory reward and the beyond-teacher Boost are the same as in Robota-PD-Fast.

\paragraph{Perceptual reward.}
The Perceptual reward $S_{\text{perc}}(\tau_i) \in [0, 1]$ scores the 3D perception of the student.
For each task object, we replay the final \texttt{locate} and \texttt{measure} calls of the student and score them against simulator ground truth along three axes: recognition (area-normalized 2D pixel error), depth (3D point or height error), and pose (Bures distance between planar covariances).
Each error $e$ is mapped to $[0, 1]$ on a log-linear scale between a precision anchor $e_{\min}$ and a saturation anchor $e_{\max}$, with $0 < e_{\min} < e_{\max}$.
The score is $s(e; e_{\min}, e_{\max}) = 1$ for $e \le e_{\min}$ and $\operatorname{clip}(\ln(e_{\max}/e)/\ln(e_{\max}/e_{\min}), 0, 1)$ otherwise.
Scores are averaged over axes and task objects and weighted by $\lambda_{\text{perc}} > 0$.
We set $\lambda_{\text{perc}} + \lambda_{\text{traj}} < 1$, so every successful rollout again outranks every failed one.

\section{Experimental Setup}
\label{sec:experimental-setup}

\subsection{Training}
\label{sec:training-setup}

All training runs in simulation, using veRL with asynchronous multi-turn rollouts.
We train on LIBERO three-suite (Spatial, Object, and Goal) and extend Robota-PD-Lite to four suites by adding LIBERO-Long.
All models build on Qwen3.8-27B.
We report compute in equivalent H100 GPU-hours.
\ifsupplement Appendix~\ref{sec:appendix} lists the optimization hyperparameters, reward coefficients, context budgets, and system settings.\fi

\paragraph{Robota-PD-Fast.}
The frozen teacher at xhigh effort and the trainable student at low effort both start from the final PEAR LIBERO-only checkpoint (step~225), which has not been trained on RoboDojo.
The experiments with Robota-PD-Fast refer to this checkpoint as PEAR.
Training runs for 40 steps and takes $\sim$0.2k equivalent H100 GPU-hours.

\paragraph{Robota-PD-Lite.}
Training has two stages (Section~\ref{sec:explicit-harness}).
In Stage~1, the privileged teacher trains for 158 steps with simulator ground-truth coordinates ($\sim$0.6k GPU-hours), and the cold-start RGB-only student trains independently for 162 steps without the Trajectory reward ($\sim$2k GPU-hours).
Stage~2 starts from the step-162 student, freezes the step-158 teacher, enables the Trajectory reward and the beyond-teacher Boost, and runs for 219 steps.
The cumulative compute of both stages is $\sim$4.7k GPU-hours, of which the Stage~1 teacher takes $\sim$0.6k.
For the four-suite model, we add LIBERO-Long and continue from the Stage~2 student with a teacher trained on all four suites.
This takes 134 steps over all 40 tasks and 64 steps over the 34 tasks that the teacher can solve.
The cumulative compute, including the four-suite teacher, is 6k+ GPU-hours.

\subsection{Evaluation}
\label{sec:evaluation-setup}

\paragraph{Low-effort manipulation (Figure~\ref{fig:robota-fast}).}
We compare Robota-PD-Fast with PEAR, both at low effort, on two benchmarks.
LIBERO four-suite (40 tasks $\times$ 50 trials, 2,000 episodes) consists of the three training suites and LIBERO-Long, which Robota-PD-Fast does not train on.
RoboDojo tests zero-shot transfer to an unseen dual-arm embodiment and two unseen tasks, General Pickup and Align Blocks (328 episodes).
We report task success rate (\%) and mean thinking tokens per turn.
Both models are measured in our own evaluation, where PEAR reaches 13.3\% on LIBERO four-suite at low effort.
The PEAR paper reports 21.9\% for the same setting~\citep{tang2026training}.

\paragraph{LIBERO three-suite manipulation (Table~\ref{tab:libero-3suites}).}
We evaluate Robota-PD-Lite on Spatial, Object, and Goal, with 10 tasks per suite and 50 trials per task (1,500 episodes, one rollout per trial).
We report success rate (\%) and cumulative training compute.
Models run under one of two protocols.
In the \emph{black-box} protocol they output poses directly, and in the \emph{harness} protocol they use our perception harness.
We compare with:
\begin{itemize}[leftmargin=*,topsep=2pt,itemsep=1pt,parsep=0pt]
  \item base Qwen3.8-27B, under both protocols;
  \item our reproduction of black-box PEAR LIBERO-only on the same three suites, trained with the same compute as Robota-PD-Lite ($\sim$4.7k GPU-hours);
  \item PEAR LIBERO-only$^\dagger$, the official weights at step~148, trained on the same three suites (13k+ GPU-hours);
  \item PEAR LIBERO-only, the official final weights at step~225, trained further on all four suites (20k+ GPU-hours), under both protocols.
\end{itemize}

\paragraph{LIBERO four-suite and robustness (Table~\ref{tab:libero-4suites}, Figure~\ref{fig:libero-robustness}).}
We evaluate the three-suite and the four-suite models on all 40 LIBERO tasks with 50 trials per task (2,000 episodes).
The four-suite Robota-PD-Lite is also evaluated under perturbations, with one rollout per episode, following PEAR~\citep{tang2026training}.
LIBERO-Plus~\citep{Fei_2026_CVPR} has 10,029 episodes in seven dimensions: background, camera, language, layout, lighting, sensor noise, and initial state of the robot.
LIBERO-Pro~\citep{zhou2025libero} has 7,999 episodes of four types: new task, swapped object positions, reworded semantics, and restyled objects.
For LIBERO-Plus, the explicit perception harness reads the live camera calibration at each capture, and sensor noise is applied to the rendered RGB frames.

\paragraph{Real-world 3D perception (Table~\ref{tab:bop-ycbv-multiview}).}
We test zero-shot multi-view localization and depth estimation on real images from BOP YCB-Video, using the three-suite Robota-PD-Lite.
The test set has 500 calibrated stereo RGB-D pairs, built from 12 cluttered tabletop scenes with 21 objects (inter-view ray angle $15^\circ$--$65^\circ$, camera baseline $\ge 0.12$\,m).
Models see the two RGB views and predict the target pixel in each, and the two rays are intersected to obtain a 3D point (\texttt{meet\_rays}).
Scores are computed on pairs with valid predictions in both views (Parsed-Only).
We report the composite score $S_{\text{perc}}^{\text{BOP}} = \frac{1}{3}(s_{\text{rec}} + s_{\text{dep}} + s_{\text{3d}})$, the mean of the 2D pointing, depth, and 3D localization scores, each in $[0, 1]$.
MaskBoth is the share of targets whose predictions fall inside the ground-truth mask in both views.
DepMAE and 3DMAE are the mean absolute depth error and the mean 3D surface error in centimeters.
Reproj is the median reprojection error of the triangulated point, in normalized $1000\times 1000$ units.

\paragraph{General reasoning and multimodal benchmarks (Table~\ref{tab:general-bench}).}
To test whether robot training affects general capabilities, we evaluate the three-suite Robota-PD-Lite on four text-reasoning benchmarks (AIME 2026~\citep{maa2026aime}, GPQA Diamond~\citep{rein2023gpqa}, IFBench~\citep{pyatkin2026generalizing}, LiveCodeBench v6~\citep{jain2025livecodebench}) and five multimodal or embodied ones (RealWorldQA~\citep{xai2024grok}, ERQA~\citep{team2025gemini}, MMMU~\citep{yue2024mmmu}, and the standard and vision settings of MMMU-Pro~\citep{yue2025mmmu}).
We report accuracy (\%) under the official protocol of each benchmark.
The scores of base Qwen3.8-27B and Qwen3.8-27B-PEAR are those reported by PEAR~\citep{tang2026training}.
Qwen3.8-27B-PEAR is its final model, which continues from PEAR LIBERO-only with RL on two RoboDojo tasks.

\section{Results}
\label{sec:results}

We first evaluate Robota-PD-Fast at low effort (Section~\ref{sec:robota-fast-results}).
We then evaluate Robota-PD-Lite in four parts: training efficiency on LIBERO three-suite (Section~\ref{sec:libero-results}), extension to four suites and robustness to perturbations (Section~\ref{sec:libero-4suite-robustness}), 3D perception on real images (Section~\ref{sec:bop-ycbv-results}), and general capabilities (Section~\ref{sec:general-bench-results}).

\subsection{Robota-PD-Fast: Success and Thinking Length at Low Effort}
\label{sec:robota-fast-results}

\begin{figure}[!htb]
\centering
\includegraphics[width=\linewidth]{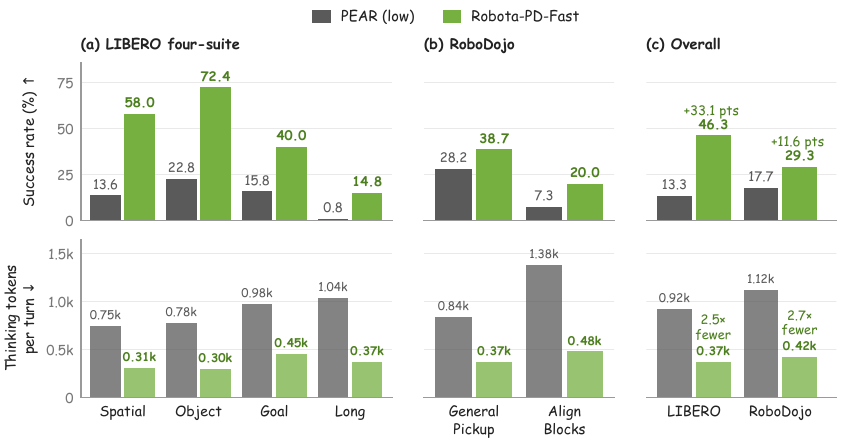}
\caption{Robota-PD-Fast and PEAR at low reasoning effort: success rate (top) and mean thinking tokens per turn (bottom) on LIBERO four-suite (a, 2,000 episodes), zero-shot RoboDojo (b, 328 episodes), and both benchmarks overall (c).}
\label{fig:robota-fast}
\end{figure}

\paragraph{LIBERO four-suite.}
At low effort, PEAR succeeds in 13.3\% of the episodes and uses 0.92k thinking tokens per turn (Figure~\ref{fig:robota-fast}a, c).
After 40 training steps, Robota-PD-Fast succeeds in 46.3\%, a gain of 33.1 points, and uses 0.37k tokens per turn, $2.5\times$ fewer.
All four suites improve: Spatial from 13.6\% to 58.0\%, Object from 22.8\% to 72.4\%, Goal from 15.8\% to 40.0\%, and Long from 0.8\% to 14.8\%.
Robota-PD-Fast is not trained on LIBERO-Long, although its starting checkpoint was.

\paragraph{Zero-shot RoboDojo.}
RoboDojo uses a dual-arm robot that neither PEAR LIBERO-only nor Robota-PD-Fast was trained on (Figure~\ref{fig:robota-fast}b, c).
Overall success rises from 17.7\% to 29.3\%, with General Pickup going from 28.2\% to 38.7\% and Align Blocks from 7.3\% to 20.0\%.
Thinking drops from 1.12k to 0.42k tokens per turn, $2.7\times$ fewer.
The reduction is largest on Align Blocks, from 1.38k to 0.48k.

\paragraph{Case study.}
Figure~\ref{fig:robota-fast-method} shows the thinking length during training and one LIBERO-Spatial episode.
PEAR solves this episode at xhigh effort and fails at low effort.
Robota-PD-Fast solves it at low effort with $8.2\times$ fewer thinking tokens than PEAR (xhigh).

\Needspace{6\baselineskip}
\subsection{Robota-PD-Lite: Training Efficiency on LIBERO Three-Suite}
\label{sec:libero-results}

\paragraph{Effect of the harness on the base model.}
Without any training, base Qwen3.8-27B succeeds in 1.9\% of the episodes when it predicts poses directly and in 10.8\% when it uses our perception harness (Table~\ref{tab:libero-3suites}).
The gain is largest on Object (1.8\% to 11.8\%) and Goal (2.8\% to 14.4\%).

\begin{figure}[!htb]
\centering
\includegraphics[width=\linewidth]{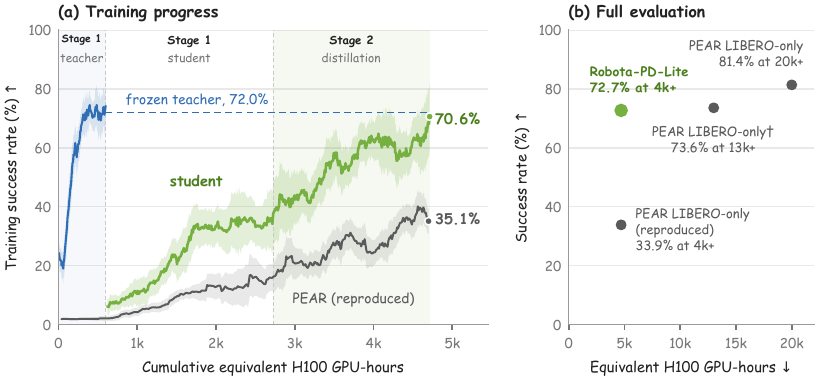}
\caption{Training on LIBERO three-suite. (a)~Unfiltered training success rate, smoothed over steps. The shading is one standard deviation of the single steps. The compute of the Stage~1 teacher is counted first, although teacher and student train independently. The dashed line is the success rate of the frozen teacher on the full evaluation. (b)~Success rate on the full evaluation (1,500 episodes) against total compute. $^\dagger$Official PEAR LIBERO-only weights at step~148, trained on the same three suites.}
\label{fig:training-curves-v1}
\end{figure}

\paragraph{Training progress.}
Figure~\ref{fig:training-curves-v1}a compares Robota-PD-Lite with our reproduction of PEAR LIBERO-only at the same total compute of $\sim$4.7k GPU-hours.
In Stage~1, the privileged teacher passes 74\% training success within $\sim$0.6k GPU-hours and reaches 72.0\% on the full evaluation.
The RGB-only student trains for $\sim$2k GPU-hours, and its training success levels off at about 35\% in the second half of the stage.
At the end of Stage~1 it reaches 46.3\% on the full evaluation, which is already above the final result of the reproduction (33.9\%).
In Stage~2, the student trains against the frozen teacher for another $\sim$2k GPU-hours, and its training success rises to 70.6\%.
The reproduction ends at 35.1\%, half of that value.

\begin{table}[!htb]
\centering
\caption{Success rates on LIBERO three-suite (500 episodes per suite). Compute is cumulative, in equivalent H100 GPU-hours, and for Stage~2 includes both Stage~1 runs. $^\dagger$Official weights at step~148, trained on the same three suites. Only the teacher receives simulator ground truth (Harness + GT). $\uparrow$: higher is better, $\downarrow$: lower is better. Best success rates are in bold.}
\label{tab:libero-3suites}
\reporttable
\begin{tabularx}{\linewidth}{@{}Xcrrrrr@{}}
\toprule
& & \tablegroup{Compute ($\downarrow$)} & \multicolumn{4}{c}{\tablegroup{Success rate (\%, $\uparrow$)}} \\
\cmidrule(lr){3-3}\cmidrule(l){4-7}
\tablehead{Model / Stage} & \tablehead{Protocol} & \tablehead{GPU-hours}
& \tablehead{Spatial} & \tablehead{Object} & \tablehead{Goal} & \tablehead{Overall} \\
\midrule
\multicolumn{7}{@{}l}{\tablegroup{Base model (zero-shot)}} \\
Qwen3.8-27B Base & Black-box & 0 & 1.2 & 1.8 & 2.8 & 1.9 \\
Qwen3.8-27B Base & Harness & 0 & 6.2 & 11.8 & 14.4 & 10.8 \\
\midrule
\multicolumn{7}{@{}l}{\tablegroup{Black-box RL baselines}} \\
PEAR LIBERO-only (reproduced) & Black-box & 4k+ & 39.2 & 30.0 & 32.4 & 33.9 \\
PEAR LIBERO-only$^\dagger$ & Black-box & 13k+ & 79.6 & 87.8 & 53.4 & 73.6 \\
PEAR LIBERO-only & Black-box & 20k+ & \textbf{85.8} & \textbf{97.0} & 61.4 & \textbf{81.4} \\
PEAR LIBERO-only & Harness & 20k+ & 7.4 & 38.4 & 18.0 & 21.3 \\
\midrule
\multicolumn{7}{@{}l}{\tablegroup{Robota-PD-Lite (ours)}} \\
\rowcolor{nvidiagreen!5}
Robota-PD-Lite (Stage 1, Teacher) & Harness + GT & $\sim$0.6k & 73.4 & 85.8 & 56.8 & 72.0 \\
\rowcolor{nvidiagreen!5}
Robota-PD-Lite (Stage 1, Student) & Harness & $\sim$2k & 49.6 & 48.8 & 40.6 & 46.3 \\
\rowcolor{nvidiagreen!5}
Robota-PD-Lite (Stage 2) & Harness & 4k+ & 72.8 & 81.4 & \textbf{64.0} & 72.7 \\
\bottomrule
\end{tabularx}
\end{table}

\paragraph{Full evaluation.}
Robota-PD-Lite reaches 72.7\% overall from RGB alone, on par with its privileged teacher (72.0\%) (Table~\ref{tab:libero-3suites}, Figure~\ref{fig:training-curves-v1}b).
The official PEAR LIBERO-only$^\dagger$ weights, trained on the same three suites, reach 73.6\% with 13k+ GPU-hours.
Robota-PD-Lite uses 4k+, over $2.7\times$ less.
The final PEAR LIBERO-only weights reach 81.4\% with 20k+ GPU-hours, over $4\times$ the compute.
Of the three suites, Goal is the hardest for both PEAR models (53.4\% and 61.4\%), and Robota-PD-Lite is ahead of both on it (64.0\%).

\paragraph{PEAR with the harness.}
When PEAR LIBERO-only has to act through our harness, its success drops from 81.4\% to 21.3\%.
A policy trained to predict poses does not transfer to the harness, so the use of the harness has to be learned during RL.

\Needspace{6\baselineskip}
\subsection{Robota-PD-Lite: Four Suites and Robustness}
\label{sec:libero-4suite-robustness}

\paragraph{LIBERO four-suite.}
Table~\ref{tab:libero-4suites} reports success on all four suites.
The three-suite Robota-PD-Lite has not been trained on LIBERO-Long and reaches 33.4\% on it, or 62.9\% overall.
PEAR LIBERO-only$^\dagger$, also trained on three suites, reaches 38.6\% and 64.9\%.
We then add LIBERO-Long and continue the distillation, which brings the cumulative compute to 6k+ GPU-hours.
Every suite improves: Spatial from 72.8\% to 77.0\%, Object from 81.4\% to 91.0\%, Goal from 64.0\% to 69.0\%, and Long from 33.4\% to 48.0\%.
The resulting model reaches 71.3\% overall, compared with 74.4\% for the final PEAR LIBERO-only model, which uses over $3\times$ the compute (20k+ GPU-hours).
It is ahead on Goal (69.0\% vs.\ 61.4\%) and behind on the other three suites.

\begin{table}[!htb]
\centering
\caption{Success rates on the LIBERO four-suite benchmark (500 episodes per suite, 2,000 episodes total). Compute is cumulative, in equivalent H100 GPU-hours. $^\dagger$Official weights at step~148. $\uparrow$: higher is better, $\downarrow$: lower is better. Best success rates are in bold.}
\label{tab:libero-4suites}
\reporttable
\begin{tabularx}{\linewidth}{@{}Xcrrrrrr@{}}
\toprule
& & \tablegroup{Compute ($\downarrow$)} & \multicolumn{5}{c}{\tablegroup{Success rate (\%, $\uparrow$)}} \\
\cmidrule(lr){3-3}\cmidrule(l){4-8}
\tablehead{Model / Stage} & \tablehead{Protocol} & \tablehead{GPU-hours}
& \tablehead{Spatial} & \tablehead{Object} & \tablehead{Goal} & \tablehead{Long} & \tablehead{Overall} \\
\midrule
\multicolumn{8}{@{}l}{\tablegroup{Trained on three suites (zero-shot on LIBERO-Long)}} \\
PEAR LIBERO-only$^\dagger$ & Black-box & 13k+ & 79.6 & 87.8 & 53.4 & 38.6 & 64.9 \\
\rowcolor{nvidiagreen!5}
Robota-PD-Lite (3-suite) & Harness & 4k+ & 72.8 & 81.4 & 64.0 & 33.4 & 62.9 \\
\midrule
\multicolumn{8}{@{}l}{\tablegroup{Trained on all four suites}} \\
PEAR LIBERO-only & Black-box & 20k+ & \textbf{85.8} & \textbf{97.0} & 61.4 & \textbf{53.2} & \textbf{74.4} \\
\rowcolor{nvidiagreen!5}
Robota-PD-Lite (4-suite) & Harness & 6k+ & 77.0 & 91.0 & \textbf{69.0} & 48.0 & 71.3 \\
\bottomrule
\end{tabularx}
\end{table}

\begin{figure}[!htb]
\centering
\includegraphics[width=\linewidth]{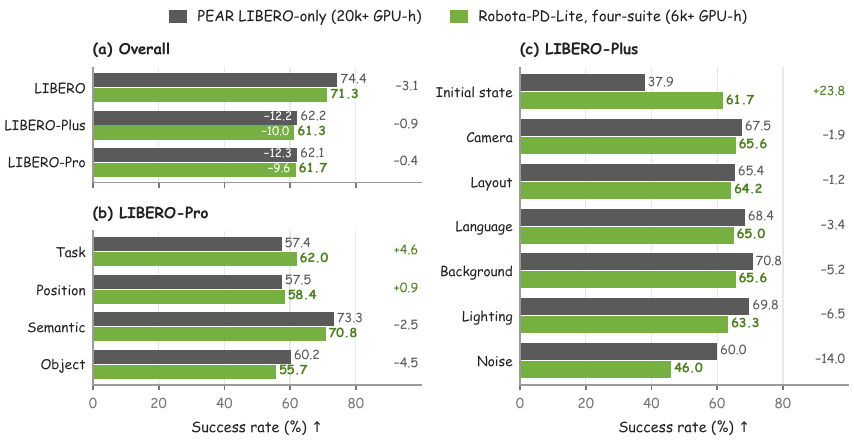}
\caption{Success rate under perturbations, compared with PEAR LIBERO-only~\citep{tang2026training}. LIBERO-Plus has 10,029 episodes and LIBERO-Pro 7,999. White numbers in (a) are the change from LIBERO, and numbers on the right are the difference to PEAR LIBERO-only, both in points.}
\label{fig:libero-robustness}
\end{figure}

\paragraph{Robustness to perturbations.}
Figure~\ref{fig:libero-robustness} compares the four-suite Robota-PD-Lite with the final PEAR LIBERO-only model~\citep{tang2026training} on LIBERO-Plus~\citep{Fei_2026_CVPR} and LIBERO-Pro~\citep{zhou2025libero}.
Overall success is similar, at 61.3\% vs.\ 62.2\% on LIBERO-Plus and 61.7\% vs.\ 62.1\% on LIBERO-Pro.
Robota-PD-Lite starts from a lower score on unperturbed LIBERO (71.3\% vs.\ 74.4\%), so it loses less: 10.0 and 9.6 points, against 12.2 and 12.3 for PEAR LIBERO-only.

On LIBERO-Pro (Figure~\ref{fig:libero-robustness}b), Robota-PD-Lite is ahead on \emph{Task} (62.0\% vs.\ 57.4\%), level on \emph{Position} (58.4\% vs.\ 57.5\%), and behind on \emph{Semantic} (70.8\% vs.\ 73.3\%) and \emph{Object} (55.7\% vs.\ 60.2\%).

On LIBERO-Plus (Figure~\ref{fig:libero-robustness}c), the largest difference is on \emph{Initial State}, where the arm starts from a perturbed pose.
Robota-PD-Lite reaches 61.7\% and PEAR LIBERO-only 37.9\%.
This fits the design of the harness, which plans each motion from the current arm pose through IK.
PEAR LIBERO-only is ahead on the other six dimensions, by 1.2 to 6.5 points on five of them and by 14.0 points on \emph{Noise} (60.0\% vs.\ 46.0\%).
\emph{Noise} is the weakest dimension for Robota-PD-Lite, likely because it makes the predicted 2D points less precise before triangulation.
On the remaining dimensions its success stays between 61.7\% and 65.6\%.

\FloatBarrier

\Needspace{6\baselineskip}
\subsection{Robota-PD-Lite: 3D Perception on Real Images}
\label{sec:bop-ycbv-results}

Robota-PD-Lite learns perception only in simulated LIBERO scenes.
Table~\ref{tab:bop-ycbv-multiview} tests it on real images from BOP YCB-Video.

\paragraph{Comparison with PEAR LIBERO-only.}
PEAR LIBERO-only has larger depth and 3D errors than the base model it was trained from, so training on black-box actions did not improve its metric perception.
Robota-PD-Lite is better than PEAR LIBERO-only in every metric.
The composite score $S_{\text{perc}}^{\text{BOP}}$ rises from 0.7756 to 0.7938.
The mean depth error falls by 16.4\% (1.89 to 1.58\,cm), the mean 3D error by 13.6\% (3.30 to 2.85\,cm), and the reprojection error by 11.2\% (7.84 to 6.96).

\begin{table}[!htb]
\centering
\caption{Zero-shot multi-view 3D perception on 500 real stereo pairs from BOP YCB-Video (Parsed-Only). DepMAE and 3DMAE are the mean depth and 3D errors. The best value in each column is in bold.}
\label{tab:bop-ycbv-multiview}
\reporttable
\begin{tabularx}{\linewidth}{@{}Xrrrrr@{}}
\toprule
\tablehead{Model}
& \tablehead{$S_{\text{perc}}^{\text{BOP}}$ ($\uparrow$)}
& \tablehead{MaskBoth ($\uparrow$)}
& \tablehead{DepMAE (cm, $\downarrow$)}
& \tablehead{3DMAE (cm, $\downarrow$)}
& \tablehead{Reproj ($\downarrow$)} \\
\midrule
Qwen3.8-27B Base & 0.7880 & 83.8\% & 1.72 & 3.11 & 7.94 \\
PEAR LIBERO-only & 0.7756 & 85.8\% & 1.89 & 3.30 & 7.84 \\
\rowcolor{nvidiagreen!5}
Robota-PD-Lite & \textbf{0.7938} & \textbf{86.1\%} & \textbf{1.58} & \textbf{2.85} & \textbf{6.96} \\
\bottomrule
\end{tabularx}
\end{table}

\paragraph{Comparison with the base model.}
Robota-PD-Lite also improves on base Qwen3.8-27B in every metric of the table.
The median depth error, which the table does not show, is close (0.97 vs.\ 0.95\,cm).
MaskBoth rises from 83.8\% to 86.1\%.
The mean depth error falls by 8.1\% (1.72 to 1.58\,cm), the mean 3D error by 8.4\% (3.11 to 2.85\,cm), and the reprojection error by 12.3\% (7.94 to 6.96).

\Needspace{6\baselineskip}
\subsection{Robota-PD-Lite: General Capabilities}
\label{sec:general-bench-results}

Table~\ref{tab:general-bench} compares Robota-PD-Lite with base Qwen3.8-27B and Qwen3.8-27B-PEAR on nine benchmarks.
On the four text-reasoning benchmarks, Robota-PD-Lite averages 89.0\%, compared with 87.2\% for the base model and 87.3\% for Qwen3.8-27B-PEAR.
On the five multimodal and embodied benchmarks, the three models are level (77.0\%, 77.2\%, and 76.8\%).
Robota-PD-Lite scores above the base model on AIME 2026 (100.0\%), LiveCodeBench v6 (91.4\%), IFBench (75.7\%), and MMMU (82.7\%).
On the other five benchmarks it stays within 1.5 points of the base model.
The largest drop is on ERQA, from 68.5\% to 67.0\%, where Qwen3.8-27B-PEAR scores 66.5\%.

\begin{table}[!htb]
\centering
\caption{Accuracy on nine general text-reasoning and multimodal benchmarks. The best value in each row is in bold.}
\label{tab:general-bench}
\reporttable
\begin{tabularx}{\linewidth}{@{}Xrrr@{}}
\toprule
& \multicolumn{3}{c}{\tablegroup{Accuracy (\%, $\uparrow$)}} \\
\cmidrule(l){2-4}
\tablehead{Benchmark}
& \tablehead{Qwen3.8-27B}
& \tablehead{Qwen3.8-27B-PEAR}
& \tablehead{Robota-PD-Lite} \\
\midrule
\multicolumn{4}{@{}l}{\tablegroup{Text reasoning}} \\
AIME 2026~\citep{maa2026aime} & 98.3 & 98.5 & \textbf{100.0} \\
GPQA Diamond~\citep{rein2023gpqa} & 89.6 & \textbf{89.7} & 88.9 \\
IFBench~\citep{pyatkin2026generalizing} & 73.0 & 72.7 & \textbf{75.7} \\
LiveCodeBench v6~\citep{jain2025livecodebench} & 88.0 & 88.4 & \textbf{91.4} \\
\emph{Average} & 87.2 & 87.3 & \textbf{89.0} \\
\midrule
\multicolumn{4}{@{}l}{\tablegroup{Multimodal and embodied}} \\
RealWorldQA~\citep{xai2024grok} & \textbf{84.1} & 83.7 & 83.1 \\
ERQA~\citep{team2025gemini} & \textbf{68.5} & 66.5 & 67.0 \\
MMMU~\citep{yue2024mmmu} & 80.7 & 81.0 & \textbf{82.7} \\
MMMU-Pro S~\citep{yue2025mmmu} & 77.3 & \textbf{77.6} & 77.1 \\
MMMU-Pro V & \textbf{75.4} & \textbf{75.4} & 75.0 \\
\emph{Average} & \textbf{77.2} & 76.8 & 77.0 \\
\bottomrule
\end{tabularx}
\end{table}

\section{Related Work}
\label{sec:related-work}

\paragraph{Multimodal agents.}
Multimodal models have moved from single-turn captioning and visual question answering to multi-turn agents that combine perception, chain-of-thought reasoning, and tool calls~\citep{wu2026sleuthvlm,wu2026st,thinking,song2026video,feng2026video,wu2025ugc}.
Without an external vision detector, open-source VLMs still struggle with metric depth, 3D grounding, and correspondence between views~\citep{yang2025qwen3,bai2025qwen3,xu2026deepseek}.
A robot needs all three, and Robota-PD-Lite trains them as part of RL.

\paragraph{Robot-use agents.}
Vision-language-action policies are trained by supervised fine-tuning on task demonstrations~\citep{intelligence2025pi_,intelligence2026pi_,fan2026captain,liu2026agenticroborl}.
Robot-use agents instead run a general-purpose VLM inside the manipulation loop~\citep{tang2026training,liu2026robota}.
Some of them predict actions directly, and others rely on a harness that offers perception, verification, and recovery as tools.
Open-source models still trail on long-horizon manipulation in both designs~\citep{tang2026training}.
We study one agent of each kind: Robota-PD-Fast predicts actions directly, and Robota-PD-Lite uses a perception harness.

\paragraph{Online RL for agents.}
Online RL in simulation needs no human demonstrations and is not bounded by an offline frontier teacher~\citep{yu2026dapo,shao2024deepseekmath,tang2026training}.
It remains expensive for robot-use agents, because binary rewards make multi-turn learning slow and long CoT traces make every turn slow.

\paragraph{Learning with privileged information.}
Privileged information is available in training but not at test time~\citep{vapnik2009new}.
Lopez-Paz et al.~\citep{lopezpaz2016unifying} connect it to knowledge distillation~\citep{hinton2015distilling}, in which a student is trained to match the outputs of a teacher.
Robot learning uses the state of the simulator in this role.
It can be given to the critic~\citep{pinto2018asymmetric}, or to a teacher policy that a student with onboard sensors then imitates, as in driving~\citep{chen2020learning} and legged locomotion~\citep{lee2020learning,kumar2021rma}.
Language models use the same idea.
On-policy distillation trains a student on its own samples with token-level feedback from a teacher~\citep{agarwal2024policy}.
In on-policy self-distillation, this teacher is the same model with access to extra context, such as a reference solution~\citep{zhao2026selfdistilled}, and privileged information has also been distilled into multi-turn agents~\citep{penaloza2026privileged}.

Most of these methods train the student to match the actions or token distributions of the teacher.
MARC~\citep{wu2026marc} is closer to our work.
It distills a teacher into a student with compressed visual tokens through a GRPO-based objective, and O-MARC~\citep{wu2026omarc} studies compression distillation for audio and video.
\methodname{} brings distillation through RL to agents that act over many turns.
The frozen teacher attempts the same task from the same state, and only the outcome of the attempt and the motion of the objects reach the student, as a reward or as a larger advantage.
The student can therefore solve a task in its own way, and it can go beyond the teacher, since a success that the teacher does not reach is strengthened.
The privilege is also not limited to extra observations, because higher reasoning effort serves the same purpose in Robota-PD-Fast.

\section{Conclusion}
\label{sec:conclusion}

We introduced \methodname{}, a privileged distillation method for robot-use agents that stays within pure RL.
A student and a frozen teacher from the same model family start from the same state, and the comparison of their outcomes shapes the rewards and advantages of the student.
The method needs no human demonstrations, external frontier teachers, or supervised loss. With higher reasoning effort as the privilege, \textbf{Robota-PD-Fast} raises the low-effort success of an existing agent from 13.3\% to 46.3\% on LIBERO four-suite and from 17.7\% to 29.3\% on zero-shot RoboDojo, with $2.5$--$2.7\times$ fewer thinking tokens per turn. With simulator ground truth as the privilege, \textbf{Robota-PD-Lite} is on par with PEAR LIBERO-only trained on the same three suites, with over $2.7\times$ less compute. Extended to four suites, it reaches 71.3\% with 6k+ GPU-hours, compared with 74.4\% with 20k+ for the final PEAR LIBERO-only model.
Its perception also carries over to real images, where the mean 3D localization error is 2.85\,cm, compared with 3.30\,cm for PEAR LIBERO-only, and it keeps the general capabilities of the base model.

\ifhasreferences
  {\small\raggedright
    \setlength{\baselineskip}{10.6pt}
    \interlinepenalty=10000
    \setlength{\bibsep}{1pt plus 0.5pt minus 0.5pt}
    \renewcommand{\bibsection}{%
      \section*{\refname}%
      \phantomsection
      \addcontentsline{toc}{section}{\refname}}
    \bibliographystyle{unsrtnat}
    \bibliography{references/references}
  }
\fi

\ifsupplement
\clearpage
\appendix
\section{Additional Details}
\label{sec:appendix}

Tables~\ref{tab:app2-training-setup} and~\ref{tab:app1-training-setup} list the training configurations of Robota-PD-Fast and Robota-PD-Lite.
Both train by RL in simulation on the LIBERO three-suite benchmark (Spatial, Object, and Goal; 30 tasks), and the four-suite extension of Robota-PD-Lite adds LIBERO-Long (40 tasks in total). Training uses veRL with fully asynchronous and disaggregated trainer and rollout pools.
At each turn, the simulator executes the agent's JSON tool call and returns the updated visual and proprioceptive observations to the running conversation context.
An episode terminates when the simulator signals task completion, when the turn or context token budget is reached, or when the response contains no valid action.

\paragraph{Hardware and asynchronous execution.}
Robota-PD-Fast trains on 64 H100 GPUs. For Robota-PD-Lite, the Stage~1 privileged teacher trains on 32 H200 GPUs, and the Stage~1 cold-start student and Stage~2 distillation each train on 16 GB200 GPUs.
All runs are asynchronous in veRL. Trainer GPUs are separate from the vLLM rollout replicas, so rollouts continue while policy weights are synchronized over NCCL after every gradient step.
Rollouts can therefore lag the current policy by up to four versions. We correct this off-policy mismatch with score centering over the sampler's top-32 log-probabilities per generated token, without truncated importance sampling.
On H100 and H200 nodes, LMCache offloads the prefix KV caches of multi-turn episodes to host memory. On GB200 nodes, vLLM serves directly from its GPU prefix cache with TensorRT-LLM attention.
In dual-branch runs, dedicated teacher replicas receive no weight updates. Student and teacher replicas both use the frozen multi-token prediction (MTP) layer of the base model for speculative decoding with 3 draft tokens.

\paragraph{Privileged harness.}
In the privileged harness, the inputs that the teacher writes for \texttt{locate} and \texttt{measure} are replaced by projected simulator ground truth, and the same geometry is computed again.
The result is accepted if it lies within 2\,mm of the true position.
Otherwise the inputs are refined to finer decimals, up to three, and if this also fails, the result of the teacher's own inputs is kept.

\begin{table}[!htbp]
\centering
\caption{Training setup of Robota-PD-Fast.}
\label{tab:app2-training-setup}
\reporttable
\begin{tabularx}{\linewidth}{@{}lX@{}}
\toprule
\tablehead{Setting} & \tablehead{Value} \\
\midrule
Base model & PEAR LIBERO-only, step~225 (used for both student initialization and the frozen teacher); frozen MTP layer from base Qwen3.8-27B used for speculative decoding \\
Reasoning effort & Frozen teacher at xhigh effort (the privilege); trainable student at low effort \\
Interface & Native black-box LIBERO action interface (no explicit perception harness; Perceptual reward $S_{\text{perc}}$ disabled) \\
RL algorithm & GRPO with DAPO dynamic group filtering, within-group standard deviation normalization, and score centering; bypass-mode REINFORCE policy loss without PPO clipping \\
Batch and pairing & 16 filtered student groups per step, each pairing $G = 8$ low-effort student rollouts with $G_T = 8$ frozen xhigh-teacher rollouts from the identical initial state (teacher rollouts carry zero gradient mask) \\
Optimization & AdamW with learning rate $10^{-6}$ and one policy update per step; token-mean loss aggregation over assistant tokens, without a KL penalty or an entropy bonus \\
Sampling & Temperature $1.0$ over the full vocabulary ($\text{top-}p = 1.0$, $\text{top-}k = -1$) \\
Schedule and compute & 40 steps on LIBERO three-suite (Spatial, Object, and Goal; 30 tasks), $\sim$0.2k eq.\ H100 GPU-h \\
Max sequence length & 262,144 tokens (4,096 prompt + 258,048 response) \\
Reward and Boost & Task reward $R_{\text{task}}$ + Trajectory reward $S_{\text{traj}}$ ($\lambda_{\text{traj}} = 0.30$ when $R_T^{\max} = 1, s_i = 0$; $\delta_T = 0.02$\,m, $\delta_S = 0.015$\,m, $\sigma = 0.15$\,m, $w_r = 0.20$, $\eta_{\text{rej}} = 0.15$) + beyond-teacher Boost ($\beta = 0.35$, $a_{\text{floor}} = 0.25$) \\
CoT reward & Dead-zone thresholds $L_{\text{floor}} = 256$, $L_0 = 1{,}024$, and $L_{\text{cap}} = 3{,}072$ thinking tokens/turn; penalty $\lambda_{\text{pen}} = 0.20$ with mean/peak weight $w_m = 0.50$ (full $-\lambda_{\text{pen}}$ on response-budget exhaustion); valid-success bonus $\lambda_{\text{bonus}} = 0.08$ (zero on parse errors) \\
Framework & veRL, fully asynchronous disaggregated trainer and rollout pools (max off-policy staleness of 4 versions) \\
GPUs & 64 H100 GPUs (8 nodes, 8 GPUs/node: 2 trainer + 6 rollout) \\
Rollout & 48 H100 GPUs (6 nodes): 12 TP=4 vLLM replicas (6 live student, 6 frozen teacher) with LMCache (700\,GB host tier per replica), 32 sessions/replica, frozen MTP speculative decoding (3 draft tokens) \\
Training & 16 H100 GPUs (2 nodes): $\text{FSDP8} \times \text{SP8}$ (one FSDP group per node, InfiniBand across nodes), 32,768 tokens/GPU, FlashAttention-3 (text) and FlashAttention-2 (vision), gradient checkpointing, activation and optimizer offloading \\
Simulators & LIBERO rendered on CPU on the rollout nodes (32 simulator servers per node) \\
\bottomrule
\end{tabularx}
\end{table}

\begin{table}[!htbp]
\centering
\caption{Training setup of Robota-PD-Lite.}
\label{tab:app1-training-setup}
\reporttable
\begin{tabularx}{\linewidth}{@{}lX@{}}
\toprule
\tablehead{Setting} & \tablehead{Value} \\
\midrule
\multicolumn{2}{@{}l}{\tablegroup{Shared RL optimization and environment}} \\
Base model & Qwen3.8-27B \\
RL algorithm & GRPO with DAPO dynamic group filtering, within-group standard deviation normalization, and score centering; bypass-mode REINFORCE policy loss without PPO clipping \\
Optimization & AdamW with learning rate $10^{-6}$ and one policy update per step; token-mean loss aggregation over assistant tokens, without a KL penalty or an entropy bonus \\
Sampling & Temperature $1.0$ over the full vocabulary ($\text{top-}p = 1.0$, $\text{top-}k = -1$) with thinking enabled \\
Benchmark & LIBERO three-suite (Spatial, Object, and Goal; 30 tasks), rendered on CPU on the rollout nodes \\
Harness budget & Explicit multi-view perception harness (\texttt{locate}, \texttt{measure}, \texttt{look}, \texttt{reach}, \texttt{note}, \texttt{finish}); 4,000-token per-turn budget, 96,136-token context cut threshold, up to 300 answers per episode \\
Max sequence length & 164,096 tokens (40,960 prompt + 123,136 response) \\
Framework & veRL, fully asynchronous disaggregated trainer and rollout pools (max off-policy staleness of 4 versions) \\
\midrule
\multicolumn{2}{@{}l}{\tablegroup{Stage 1: Separate teacher and cold-start student training}} \\
Privileged teacher & Initialized from Qwen3.8-27B; trained for 158 steps ($\sim$0.6k eq.\ H100 GPU-h) in the privileged explicit harness (simulator ground-truth object coordinates and heights); single-branch groups ($G = 8$, $G_T = 0$), 16 filtered groups per step; Task reward $R_{\text{task}}$ only \\
Teacher GPUs & 32 H200 GPUs (4 nodes, 8 GPUs/node: 1 trainer + 3 rollout). Rollout: TP=4 with LMCache (700\,GB host tier), 32 sessions/replica, frozen MTP speculative decoding (3 draft tokens). Training: $\text{FSDP8} \times \text{SP8}$, 20,512 tokens/GPU, FlashAttention-3 (text) and FlashAttention-2 (vision), gradient checkpointing, optimizer offloading \\
Cold-start student & Initialized from Qwen3.8-27B; trained independently for 162 steps ($\sim$2k eq.\ H100 GPU-h) in the unprivileged RGB-only explicit harness; 16 filtered groups per step ($G = 8$); Task reward $R_{\text{task}}$ and Perceptual reward $S_{\text{perc}}$ ($\lambda_{\text{perc}} = 0.30$, 32 offline CPU scoring workers), without Trajectory reward \\
Student GPUs & 16 GB200 GPUs (4 nodes, 4 GPUs/node: 1 trainer + 3 rollout). Rollout: TP=2 without LMCache, TRT-LLM attention, 64 sessions/replica, frozen MTP speculative decoding (3 draft tokens). Training: $\text{FSDP4} \times \text{SP4}$, 69,632 tokens/GPU, FlashAttention-4, gradient checkpointing, optimizer offloading \\
\midrule
\multicolumn{2}{@{}l}{\tablegroup{Stage 2: Frozen-teacher dual-branch privileged distillation}} \\
Initialization & Student initialized from Stage~1 step-162 student; teacher frozen throughout Stage~2 at Stage~1 step-158 privileged teacher \\
Schedule and batch & 219 steps ($\sim$4.7k cumulative eq.\ H100 GPU-h including Stage~1 teacher and student); 16 filtered student groups per step, pairing $G = 8$ student rollouts with $G_T = 8$ frozen-teacher rollouts from the identical initial state (teacher rollouts carry zero gradient mask) \\
Reward and Boost & Task reward $R_{\text{task}}$ + Perceptual reward $S_{\text{perc}}$ ($\lambda_{\text{perc}} = 0.30$) + Trajectory reward $S_{\text{traj}}$ ($\lambda_{\text{traj}} = 0.30$ when $R_T^{\max} = 1, s_i = 0$; object motion thresholds $\delta_T = 0.02$\,m, $\delta_S = 0.015$\,m; $\sigma = 0.15$\,m; reach weight $w_r = 0.20$; rejection discount $\eta_{\text{rej}} = 0.15$) + beyond-teacher Boost ($\beta = 0.35$, $a_{\text{floor}} = 0.25$) \\
Stage 2 GPUs & 16 GB200 GPUs (4 nodes, 4 GPUs/node: 1 trainer + 3 rollout); same $\text{FSDP4} \times \text{SP4}$ and TP=2 layout as Stage~1 student, with rollout capacity split evenly between live student and frozen teacher pools (frozen MTP with 3 draft tokens enabled on both pools) \\
Four-suite extension & Continues from the step-219 student with LIBERO-Long added and a frozen four-suite privileged teacher; 134 steps over all 40 tasks, then 64 steps over the 34 teacher-solvable tasks (6k+ cumulative eq.\ H100 GPU-h, including the four-suite teacher) \\
\bottomrule
\end{tabularx}
\end{table}

\fi
\end{document}